\documentclass{article}
\usepackage[T1]{fontenc}
\usepackage{iclr2027_conference,times}

\usepackage{amsmath,amsfonts,bm}

\def\eqref#1{equation~\ref{#1}}

\def\1{\bm{1}}

\DeclareMathAlphabet{\mathsfit}{\encodingdefault}{\sfdefault}{m}{sl}
\SetMathAlphabet{\mathsfit}{bold}{\encodingdefault}{\sfdefault}{bx}{n}

\usepackage{amsmath}
\usepackage{amssymb}
\usepackage{booktabs}
\usepackage{graphicx}
\usepackage{mathtools}
\usepackage{microtype}
\usepackage{xcolor}
\usepackage{xspace}
\usepackage{hyperref}
\usepackage{url}
\hypersetup{hidelinks, pdfauthor={Kai Cheng, Yiyi Liao},
  pdftitle={AfterImage: Object-Grounded Attention for Vision-Language-Action Policies}}

\definecolor{corablue}{RGB}{35,74,112}
\definecolor{corafill}{RGB}{239,245,250}
\definecolor{coratrain}{RGB}{116,69,127}

\newcommand{\method}{CORA\xspace}
\newcommand{\methodfull}{Conditional Object-Region Attention}

\newcounter{paperalgorithm}
\renewcommand{\thepaperalgorithm}{\arabic{paperalgorithm}}
\newenvironment{paperalgorithm}[1][t]{%
  \begin{figure}[#1]
  \refstepcounter{paperalgorithm}
  \centering
  \begin{minipage}{0.98\linewidth}
  \hrule\vspace{0.45em}
}{%
  \vspace{0.35em}\hrule
  \end{minipage}
  \end{figure}
}
\newcommand{\paperalgorithmcaption}[1]{%
  \noindent\textbf{Algorithm \thepaperalgorithm: #1}\par\vspace{0.45em}}
\newenvironment{paperalgorithmic}{%
  \begin{list}{}{%
    \setlength{\leftmargin}{2.7em}%
    \setlength{\labelwidth}{2.1em}%
    \setlength{\labelsep}{0.4em}%
    \setlength{\topsep}{0.2em}%
    \setlength{\partopsep}{0pt}%
    \setlength{\parsep}{0pt}%
    \setlength{\itemsep}{0.12em}}%
}{\end{list}}
\newcommand{\algline}[2]{%
  \item[\hbox to 2.1em{\hfil #1:}]#2}
\newcommand{\algindent}{\hspace*{1.2em}}

\title{AfterImage: Object-Grounded Attention for Vision--Language--Action Policies}
\author{Kai Cheng, Yiyi Liao\thanks{Corresponding author.}\\
Zhejiang University\\
\texttt{\{chengkai,yiyi.liao\}@zju.edu.cn}\\
\normalfont Project page: \url{https://cyanhaze.github.io/projects/AfterImage/}}
\iclrfinalcopy

\begin{document}
\setcounter{footnote}{1} 
\maketitle
\pagestyle{plain}

\begin{abstract}
Vision--language--action policies rely on positional encoding both to
construct visual representations and to retrieve visual evidence for
control. We uncover a \emph{cross-modal positional asymmetry} in these
two processes. Removing rotary position embeddings from image queries
and keys can severely impair manipulation, even when removing them
exclusively from action-to-image attention has little effect. This
finding suggests that action queries can retrieve spatial cues already
encoded in visual features. Across tabletop and dexterous manipulation,
we further identify a low-frequency rotary subspace in which disabling
positional rotations has little effect on aggregate success. Motivated
by these observations, we introduce \mbox{\textbf{AfterImage}}, which
adapts how action queries retrieve visual information through this
subspace. Our \methodfull{} (\method) mechanism uses object-region
supervision to redistribute attention toward task-relevant objects
while preserving each query's total visual attention budget. Across
two policy backbones, AfterImage improves manipulation robustness under
visual perturbations without requiring object masks or external
perception models at inference.
\end{abstract}

\section{Introduction}
\label{sec:introduction}

Robot manipulation requires both understanding a scene and retrieving
the visual evidence needed to act within it. A robot reaching for a mug
must first locate it among nearby objects. As the gripper approaches,
the gap between its fingers and the handle guides the final adjustment.
In vision--language--action (VLA) policies, attention connects visual
representations to action generation
\citep{brohan2023rt1,zitkovich2023rt2,kim2024openvla}.

A change in viewpoint can disrupt manipulation
\citep{pumacay2024colosseum,fei2025liberoplus,guo2026robustvla}.
Even when the mug and gripper stay fixed, moving the camera can shift
the handle to a different image patch. In policies such as $\pi_0$ and $\pi_{0.5}$
\citep{black2024pi0,physicalintelligence2025pi05}, rotary position
embeddings (RoPE) \citep{su2021roformer} encode relative positions
in the token sequence. These rotations shape both how image tokens
acquire spatial context and how action queries score those tokens.
\emph{Once image features carry spatial cues, how much does control
depend on the relative sequence positions of action queries and image keys?}

We selectively disable RoPE in frozen policies and measure closed-loop
success (Section~\ref{sec:diagnostics}). On LIBERO \citep{liu2023libero},
we find a \emph{cross-modal positional asymmetry}. Removing RoPE from
image queries and keys sharply reduces success, yet restricting removal
to action-to-image ($\mathrm{A}\!\rightarrow\!\mathrm{I}$) attention has
little effect. On DexJoCo \citep{wang2026dexjoco}, removing all rotations
in this relation impairs control. Removing just the 24 lowest-frequency
pairs changes aggregate success by less than one percentage point on
both benchmarks.

This pattern suggests that action queries can draw on spatial cues
already present in image features. Because image keys also serve other
queries, we leave the keys unchanged and modify action queries only
when they score image keys. We retain the pretrained rotations and
restrict the learned update to the 24 lowest-frequency rotary pairs
(Low-24) of each action query.

\newpage
How should we train these queries to select the right patches?
Action objectives leave visual selection implicit
\citep{chi2023diffusionpolicy,lipman2023flowmatching}, while object
masks can supervise attention directly \citep{jia2026guidedvla}.
Consider the mug again. A query can assign more attention to the mug
by increasing its attention to the entire image, even if the mug's
share of visual attention stays fixed. We call this shortcut
\emph{attention inflation}.

\begin{figure}[t]
  \centering
  \includegraphics[width=\linewidth]{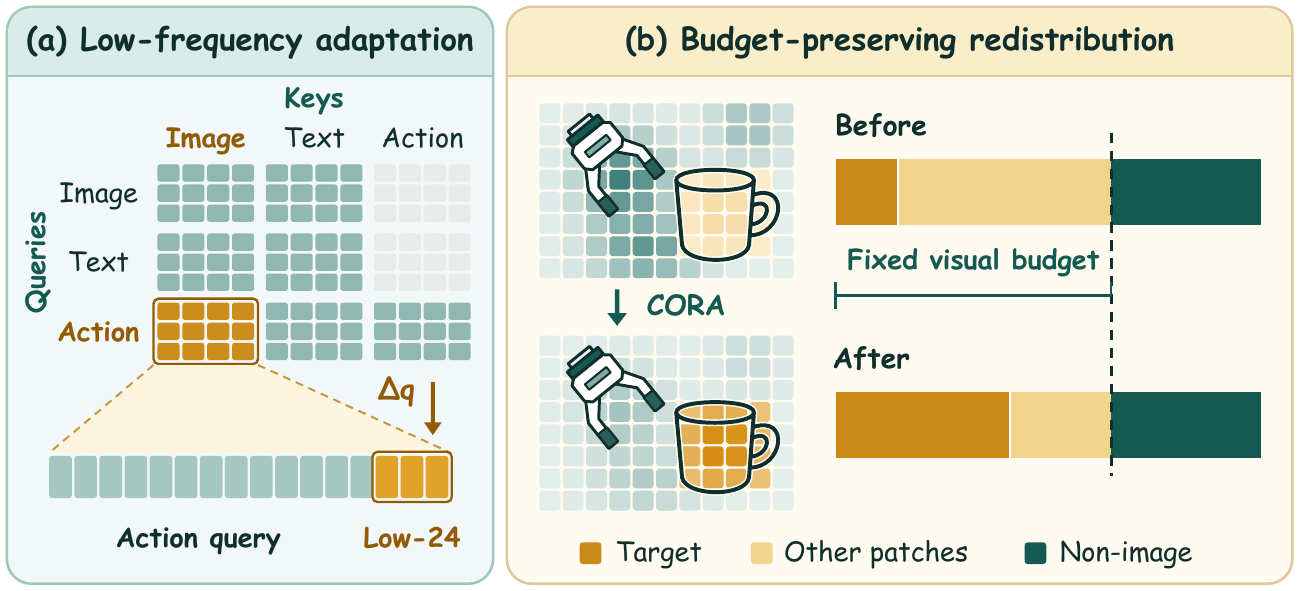}
  \caption{\textbf{How \method redirects visual attention.}
  \textbf{(a)} \method adds a bounded residual $\Delta\mathbf{q}$ to the
  24 lowest-frequency rotary pairs (Low-24) of each action query.
  The update affects only action-to-image scores (gold block).
  \textbf{(b)} The bars compare attention before and after the update
  for a fixed input, action query, and head. In this example,
  the mug receives a larger share of the visual budget. Normalization
  keeps the budget (dashed line) and attention to non-image tokens fixed.}
  \label{fig:framework}
  \label{fig:method}
\end{figure}

We introduce \textbf{AfterImage}, which uses \methodfull{} (\method)
to redistribute each action query's existing visual attention budget.
A bounded update to the query's low-frequency components changes the
relative scores of image patches (Figure~\ref{fig:method}(a)).
A closed-form normalization preserves the query's total attention to
images in each adapted head. Any extra attention to the mug must then
come from other image patches (Figure~\ref{fig:method}(b)).
Object masks guide the update during training through an auxiliary
loss whose gradients reach only the adapter.

Across 400 shared initial observations from LIBERO-Plus and LIBERO-PRO,
\method increases the mean share of visual attention devoted to task
objects on both backbones. On LIBERO-Plus, the largest gains in closed-loop
success occur under camera shifts for $\pi_{0.5}$ and background changes
for $\pi_0$. On each of two DexJoCo tasks, the low-frequency adapter
outperforms the baseline and differs from a full-band adapter by one
success in 150 episodes (Section~\ref{sec:experiments}).

Our contributions are threefold.
\begin{itemize}
  \item \textbf{Cross-modal positional asymmetry.}
  We uncover an asymmetry in how VLA policies depend on rotary positional
  encoding across attention relations, identifying a low-frequency
  subspace for adapting action-to-image retrieval.
  \item \textbf{Budget-preserving visual routing.}
  \method adapts the low-frequency components of action queries through
  object-region supervision. We derive a closed-form normalization that
  lets each query change \emph{where} it attends while preserving
  \emph{how much} attention it assigns to images.
  \item \textbf{Object-grounded policy adaptation.}
  With 295K additional parameters, AfterImage improves zero-shot
  LIBERO-Plus success on both $\pi_0$ and $\pi_{0.5}$. In a matched
  $\pi_0$ ablation, \method outperforms direct object-attention
  supervision by 4.07 percentage points.
\end{itemize}

\clearpage
\section{Related Work}
\label{sec:related}

\paragraph{Vision--Language--Action Policies.}
VLA policies transfer knowledge from multimodal pretraining to robot
manipulation \citep{driess2023palme,zitkovich2023rt2,openx2024,kim2024openvla}.
Spatial tokens, trajectories, and predicted visual futures enrich the
visual information available for control
\citep{qu2025spatialvla,zheng2025tracevla,zhao2025cotvla}.
Policies can predict action chunks directly or refine noisy actions
over several steps
\citep{zhao2023act,chi2023diffusionpolicy,kim2025openvlaoft}.
In flow-based policies such as $\pi_0$ and $\pi_{0.5}$
\citep{black2024pi0,physicalintelligence2025pi05}, the action expert
repeatedly queries image tokens as it denoises an action chunk.
We study how positional encoding affects this retrieval process.

\paragraph{Object-Centric Manipulation.}
Changes in viewpoint, background, and clutter can disrupt manipulation
\citep{pumacay2024colosseum,fei2025liberoplus,zhou2025liberopro,guo2026robustvla}.
Object-centric representations help policies locate task-relevant
regions across scenes \citep{shridhar2022cliport,goyal2023rvt}.
Some methods supply object masks, affordances, or relational keypoints
at inference
\citep{stone2023moo,huang2024rekep,huang2025roboground,zhu2025objectvla,vo2025obeyedvla}.
GuidedVLA \citep{jia2026guidedvla} uses region labels to supervise
selected attention heads during training. A labeled object can receive
more attention as the total visual budget grows or as the object's
share of that budget increases. \method holds the budget fixed for
each adapted query and head so that supervision guides the distribution
across patches.

\paragraph{Efficient Adaptation and RoPE.}
LoRA and lightweight adapters specialize pretrained transformers with
few trainable parameters \citep{hu2022lora,chen2022adaptformer}.
For an action-query adapter, a key design choice is which dimensions
to update. RoPE groups query and key dimensions into pairs that rotate
at different frequencies \citep{su2021roformer}. Prior work examines
the roles of these frequencies in language models \citep{barbero2024round}
and extends rotary embeddings to visual and multimodal representations
\citep{heo2024ropevit,wang2024qwen2vl}. To choose which query dimensions
to adapt, we measure how closed-loop success changes when we disable
RoPE in specific attention relations and frequency bands.

\section{Cross-modal Positional Asymmetry in VLAs}
\label{sec:diagnostics}

\subsection{Positional Encoding in Flow-Based VLAs}
\label{sec:rope}

In $\pi_0$ and $\pi_{0.5}$, rotary position embeddings (RoPE) rotate
queries and keys according to their positions in the sequence of
visual, language, and action tokens
\citep{su2021roformer,black2024pi0,physicalintelligence2025pi05}.
For a query $\mathbf{q}_i$ and key $\mathbf{k}_j$ at sequence positions
$p_i$ and $p_j$, the attention logit is
\begin{equation}
  z_{ij} =
  \frac{(R_{p_i}\mathbf{q}_i)^\top (R_{p_j}\mathbf{k}_j)}{\sqrt{d_h}}
  = \frac{\mathbf{q}_i^\top R_{p_j-p_i}\mathbf{k}_j}{\sqrt{d_h}},
  \label{eq:relative-rope}
\end{equation}
where $d_h$ is the head dimension and $R_p$ is a block-diagonal matrix
whose $2\times2$ blocks rotate coordinate pairs at distinct frequencies.
Replacing a block of $R_{p_j-p_i}$ with the identity leaves the dot
product of the corresponding unrotated components in the score.

We intervene at two levels. At the token level, we disable rotations
on the queries and keys of a given token type. At the relation level,
we disable them only when a specified type of query scores a specified
type of key. We freeze the policy weights and measure closed-loop
success under each intervention.

\subsection{Relation-Specific Positional Sensitivity}
\label{sec:relation-sensitivity}

We evaluate seven conditions on a frozen $\pi_{0.5}$ policy on LIBERO
\citep{liu2023libero}. Each condition covers 6,000 episodes across
four suites (Table~\ref{tab:libero-rope-identity}).

\begin{table}[htbp]
  \centering
  \caption{Frozen-policy success (\%) on LIBERO. Q/K identity disables
  rotations on the indicated tokens. The last three rows restrict this
  change to action-to-image scores. $\Delta$ is the difference from
  Stock before rounding (counts in Appendix Table~\ref{tab:libero-rope-identity-full}).}
  \label{tab:libero-rope-identity}
  \small
  \setlength{\tabcolsep}{3pt}
  \begin{tabular*}{\linewidth}{@{\extracolsep{\fill}}lrrrrrr@{}}
    \toprule
    Intervention & LIBERO-10 & Goal & Object & Spatial & Overall & $\Delta$ (pp) \\
    \midrule
    Stock RoPE & 92.47 & 97.67 & 98.73 & 98.80 & 96.92 & --- \\
    \midrule
    All Q/K identity    & 21.27 & 51.07 & 49.93 & 32.93 & 38.80 & $-58.12$ \\
    Image Q/K identity  & 28.07 & 70.40 & 65.27 & 40.13 & 50.97 & $\mathbf{-45.95}$ \\
    Action Q/K identity & 88.27 & 96.07 & 96.00 & 92.80 & 93.28 & $-3.63$ \\
    \midrule
    A$\rightarrow$I Low-24   & 91.20 & 97.47 & 98.93 & 98.67 & 96.57 & $-0.35$ \\
    A$\rightarrow$I High-24  & 93.87 & 97.73 & 98.47 & 98.07 & 97.03 & $+0.12$ \\
    A$\rightarrow$I Full-128 & 92.53 & 97.47 & 98.47 & 97.93 & 96.60 & $\mathbf{-0.32}$ \\
    \bottomrule
  \end{tabular*}
\end{table}

\paragraph{Token-level interventions.}
Removing RoPE globally lowers success from 96.92\% to 38.80\%.
Removing it from image queries and keys alone lowers success to 50.97\%,
a drop of 45.95 percentage points (pp). The corresponding drop
for action tokens is 3.63~pp. Because an image key can serve several
types of queries, the image-token intervention affects multiple relations.

\paragraph{Relation-level interventions.}
We isolate action-to-image ($\mathrm{A}\!\rightarrow\!\mathrm{I}$)
attention by using unrotated queries and keys only when an action query
scores an image key. All other interactions retain their original rotations.
Disabling all 128 rotations in this relation yields 96.60\% success,
0.32~pp below baseline. Removing only the lowest or highest 24 pairs
yields 96.57\% and 97.03\%, respectively.

The gap between the 45.95~pp and 0.32~pp drops reveals a
\emph{cross-modal positional asymmetry}. The result is consistent
with action queries using spatial cues already encoded in
contextualized image features.

\subsection{Full and Partial RoPE Removal on DexJoCo}
\label{sec:frequency-sensitivity}

We repeat the action-to-image ablation on 11 DexJoCo tasks
\citep{wang2026dexjoco} under object randomization (RandObj) and full
randomization (RandFull).

\begin{table}[htbp]
  \centering
  \caption{Action-to-image RoPE ablations on frozen DexJoCo policies.
  Full-128 disables all rotary pairs and Low-24 disables the 24 lowest-frequency pairs.
  Each success rate (\%) covers 150 episodes per task and condition (50 per seed).}
  \label{tab:dexjoco-action-image-positional-ablation}
  \small
  \setlength{\tabcolsep}{3.8pt}
  \begin{tabular*}{\textwidth}{@{\extracolsep{\fill}}lrrrrrr@{}}
    \toprule
    & \multicolumn{3}{c}{RandObj}
    & \multicolumn{3}{c}{RandFull} \\
    \cmidrule(lr){2-4}\cmidrule(lr){5-7}
    Task & Stock & Full-128 & Low-24 & Stock & Full-128 & Low-24 \\
    \midrule
    Bimanual Assembly       & 3.33 & 0.00 & 3.33 & 0.67 & 0.00 & 0.00 \\
    Bimanual Hanoi          & 16.00 & 0.00 & 22.00 & 33.33 & 0.67 & 28.00 \\
    Bimanual Microwave Cook & 56.00 & 7.33 & 54.00 & 70.67 & 12.00 & 71.33 \\
    Bimanual Photograph     & 54.00 & 0.00 & 58.00 & 21.33 & 0.00 & 24.00 \\
    Bimanual Unlock iPad    & 26.67 & 0.00 & 34.00 & 24.67 & 0.00 & 28.00 \\
    Fold Glasses            & 68.67 & 57.33 & 66.00 & 44.67 & 34.00 & 42.67 \\
    Hammer Nail             & 86.67 & 68.67 & 83.33 & 21.33 & 16.67 & 20.00 \\
    Click Mouse             & 58.67 & 58.67 & 68.00 & 52.67 & 52.67 & 52.67 \\
    Pick Bucket             & 88.67 & 80.67 & 85.33 & 73.33 & 30.67 & 70.00 \\
    Pinch Tongs             & 20.00 & 14.00 & 12.00 & 19.33 & 14.67 & 20.00 \\
    Water Plant             & 83.33 & 23.33 & 85.33 & 78.00 & 38.00 & 76.00 \\
    \midrule
    \textbf{11-task aggregate}
      & \textbf{51.09} & \textbf{28.18} & \textbf{51.94}
      & \textbf{40.00} & \textbf{18.12} & \textbf{39.33} \\
    \bottomrule
  \end{tabular*}
\end{table}

Full-128 lowers aggregate success by 22.91~pp under RandObj and 21.88~pp under
RandFull (Table~\ref{tab:dexjoco-action-image-positional-ablation}).
For Low-24, the corresponding changes are $+0.85$ and $-0.67$~pp,
compared with $-0.35$~pp on LIBERO (Table~\ref{tab:libero-rope-identity}).
Under RandObj, task-level changes for Low-24 range from $-8.00$~pp on
Pinch Tongs to $+9.33$~pp on Click Mouse.

\subsection{Implications for Visual Routing}
\label{sec:routing-implications}

We choose the 24 lowest-frequency pairs because removing their rotations
has little effect on aggregate success across both benchmarks. We retain
these rotations and learn a query residual that changes only action-to-image
logits. Because visual and non-visual keys share a softmax, the residual
alone can change the total attention assigned to images. This motivates
the budget constraint in Section~\ref{sec:conservation}.

\clearpage
\section{Conditional Object-Region Attention}
\label{sec:method}

In each adapted head, \method learns how to distribute an action query's
attention across image patches while preserving the total attention
assigned to images (Figure~\ref{fig:method}).

\subsection{Visual Attention Budget and Spatial Routing}
\label{sec:problem}

For a fixed action query $q$ in one head, write $z_i = z_{qi}$ for
the logit of key $i$ in Equation~\ref{eq:relative-rope}. The set $\mathcal{I}$
contains valid image patches across all camera views. The shared
softmax over visual and non-visual keys \citep{vaswani2017attention}
assigns each key probability
\begin{equation}
  P_i = \frac{\exp(z_i)}{Z_{\mathcal{I}} + Z_{\neg\mathcal{I}}},
  \label{eq:joint-softmax}
\end{equation}
where $Z_{\mathcal I}=\sum_{j\in\mathcal I}\exp(z_j)$ and
$Z_{\neg\mathcal I}=\sum_{j\notin\mathcal I}\exp(z_j)$.
For an image key, we factor this probability into the total attention
assigned to images and its distribution across patches,
\begin{equation}
  P_i = M_{\mathcal{I}} \cdot \rho_i, \qquad
  M_{\mathcal{I}} = \frac{Z_{\mathcal{I}}}{Z_{\mathcal{I}} + Z_{\neg\mathcal{I}}}, \qquad
  \rho_i = \frac{\exp(z_i)}{Z_{\mathcal{I}}}, \quad i \in \mathcal{I}.
  \label{eq:budget-factorization}
\end{equation}
Here $M_{\mathcal I}$ is the \emph{visual attention budget}, and
$\rho_i$ specifies the fraction of this budget assigned to patch $i$.

\paragraph{Attention inflation.}
For a mask with patch occupancies $m_i\in[0,1]$, a common auxiliary
objective rewards attention on the target region \citep{jia2026guidedvla}.
Equation~\ref{eq:budget-factorization} exposes two ways to reduce this loss,
\begin{equation}
  \mathcal{L}_{\text{aux}} = -\log \sum_{i\in\mathcal{I}} P_i m_i = -\log M_{\mathcal{I}} - \log \sum_{i\in\mathcal{I}} \rho_i m_i.
  \label{eq:aux-decomp}
\end{equation}
A policy can improve spatial selection, or it can raise all visual
logits together. The latter increases $M_{\mathcal I}$ while leaving
$\rho_i$ unchanged. We call this shortcut \emph{attention inflation}.
\method holds the visual budget fixed within each intervention and
learns how to redistribute it.

\subsection{Low-Frequency Action Query Adaptation}
\label{sec:adapter}

The Low-24 band $\mathcal B$ consists of the $K=24$ lowest-frequency
rotary pairs of an action query. We retain the pretrained rotations and
restrict the query residual to $\mathcal B$, leaving the shared image
keys unchanged.
For layer $l$, head $h$, and action query $q$, a bias-free matrix
$W_{lh}\in\mathbb R^{D\times 2K}$ maps the pre-attention state
$x_{lq}\in\mathbb R^D$ to a residual bounded relative to the base query,
\begin{equation}
  \Delta\mathbf{q}_{lhq,\mathcal{B}}
  = \alpha \cdot \operatorname{sg}\bigl(\|\mathbf{q}_{lhq,\mathcal{B}}\|_2\bigr) \cdot
    \frac{x_{lq}W_{lh}}{\sqrt{1 + \|x_{lq}W_{lh}\|_2^2}},
  \label{eq:bounded-query}
\end{equation}
where $\operatorname{sg}$ stops gradients through the base query norm.
The map $v/\sqrt{1+\|v\|_2^2}$ bounds the residual norm by
$\alpha=0.25$ times the query norm in $\mathcal B$.
Zero initialization of $W_{lh}$ recovers the original policy.

We rotate the residual at the action position $p_q$ and the image
key at $p_i$ using their original RoPE frequencies.
For image key $i$, the resulting logit increment is
\begin{equation}
  d_{lhqi}=\frac{1}{\sqrt{d_h}}
  \left(R_{p_q,\mathcal B}\,\Delta\mathbf q_{lhq,\mathcal B}\right)^\top
  \left(R_{p_i,\mathcal B}\,\mathbf k_{lhi,\mathcal B}\right).
  \label{eq:logit-increment}
\end{equation}
Only the action-to-image logits in the gold block of
Figure~\ref{fig:method}(a) receive this increment.
We suppress layer, head, and query indices below.

\subsection{Budget-Preserving Normalization}
\label{sec:conservation}

Adding $d_i$ can change the total attention assigned to images.
To preserve the visual budget we require
\begin{equation}
  \sum_{i \in \mathcal{I}} \exp(z_i') = \sum_{i \in \mathcal{I}} \exp(z_i) = Z_{\mathcal{I}}.
  \label{eq:conservation-condition}
\end{equation}
We set $z'_i=z_i+d_i-c$ for $i\in\mathcal I$, keeping all non-visual
logits unchanged. Substituting into Equation~\ref{eq:conservation-condition}
gives
\begin{equation}
  \sum_{i \in \mathcal{I}} \exp(z_i + d_i - c) = \exp(-c) \sum_{i \in \mathcal{I}} \exp(z_i + d_i) = Z_{\mathcal{I}}.
\end{equation}
Solving for $c$ yields a closed-form Log-Sum-Exp (LSE) correction,
\begin{equation}
  c = \operatorname{LSE}_{i\in\mathcal{I}}(z_i + d_i) - \operatorname{LSE}_{i\in\mathcal{I}}(z_i).
  \label{eq:mass-preserving}
\end{equation}
The shared softmax denominator remains $Z_{\mathcal I}+Z_{\neg\mathcal I}$.
The updated visual probabilities are therefore
\begin{equation}
  P'_i = M_{\mathcal{I}} \cdot \frac{\exp(z_i + d_i)}{\sum_{j\in\mathcal{I}} \exp(z_j + d_j)} = M_{\mathcal{I}} \cdot \rho'_i, \quad i \in \mathcal{I},
  \label{eq:conserved-routing}
\end{equation}
and each non-visual probability remains unchanged for a fixed input
to the given layer, head, and query. Subsequent layers receive the
updated attention output (Appendix~\ref{app:conservation}).

In Figure~\ref{fig:method}(b), the dashed line marks the fixed visual
budget $M_{\mathcal I}$. The two shades of gold show how changes in
patch shares from $\rho_i$ to $\rho'_i$ redistribute this budget
between the mug and the rest of the image.

\subsection{Learning from Object Regions}
\label{sec:route-loss}

\paragraph{Stage-aware region targets.}
In our LIBERO demonstrations, the mask tracks the object being manipulated
throughout each interaction, including after grasping. In multi-stage tasks,
the target switches when a new subgoal involves a different object.
The masks exclude destination receptacles, placement surfaces, and surrounding
fixtures, leaving the policy to infer spatial relationships from action supervision.

Let $m_i \in [0, 1]$ be the fraction of image patch $i$ covered by the target.
For each action query, we pool attention across the selected heads
$\mathcal{H}$ and compute the fraction of visual attention on the target,
\begin{equation}
  r_{lq} = \frac{\sum_{h\in\mathcal{H}} \sum_{i\in\mathcal{I}} P'_{lhqi} m_i}{\sum_{h\in\mathcal{H}} M_{\mathcal{I}, lhq}}.
  \label{eq:conditional-region-mass}
\end{equation}
Pooling before division weights each head by its own visual budget and
allows the heads to specialize in different regions.

For the subset $\mathcal V$ of examples with visible targets, we average
the negative log ratio over layers $\mathcal S$ and the first five action
queries $\mathcal Q=\{0,\ldots,4\}$,
\begin{equation}
  \mathcal{L}_{\mathrm{route}} = -\frac{1}{|\mathcal{V}|\,|\mathcal{S}|\,|\mathcal{Q}|}
    \sum_{b\in\mathcal{V}}\sum_{l\in\mathcal{S}}\sum_{q\in\mathcal{Q}} \log r^{(b)}_{lq}.
  \label{eq:route-loss}
\end{equation}
The training objective combines flow matching and region supervision,
\begin{equation}
  \mathcal{L} = \mathcal{L}_{\mathrm{flow}} + \lambda_{\mathrm{route}} \mathcal{L}_{\mathrm{route}},
  \label{eq:total-loss}
\end{equation}
with $\lambda_{\mathrm{route}}=0.05$. All examples contribute to the
flow loss, including those with no visible target.

\subsection{Dual-Path Training and Deployment}
\label{sec:gradient-isolation}

In the action forward pass, the adapter changes the predicted actions
and receives gradients from the flow loss. To restrict the region loss
to the current layer's adapter, we recompute its logit increment using
detached inputs,
\begin{equation}
  \bar{d}_{lhqi} = \operatorname{adapter}\bigl(\operatorname{sg}(x_{lq}),
    \operatorname{sg}(\mathbf{q}_{lhq,\mathcal{B}}),
    \operatorname{sg}(\mathbf{k}_{lhi,\mathcal{B}}); W_{lh}\bigr).
\end{equation}
We also detach the base logits before applying the same LSE correction.
The remaining trainable parameters $\theta$ and adapter weights $W$
therefore receive the gradients
\begin{equation}
  g_\theta = \nabla_\theta \mathcal{L}_{\mathrm{flow}}, \qquad
  g_W = \nabla_W \mathcal{L}_{\mathrm{flow}} + \lambda_{\mathrm{route}} \nabla_W \mathcal{L}_{\mathrm{route}}.
\end{equation}

\paragraph{Deployment.}
Inference uses the query residual and normalization at each denoising
step. The masks and auxiliary branch are needed only during training.
The six $1024\times48$ projection matrices across three layers and
two heads add 294,912 parameters (1.18\,MB in FP32).

\clearpage
\section{Experiments}
\label{sec:experiments}

\subsection{Experimental Setup}
\label{sec:setup}

\paragraph{Training and baselines.}
We fine-tune $\pi_0$ and $\pi_{0.5}$ on 1,722 LIBERO demonstration
trajectories (40 tasks, 277,947 frames) for 20,000 steps.
Stock and \method share initialization, sampling, action chunking,
and optimization settings (Appendix~\ref{app:implementation}).
\method also uses stage-aware object masks \citep{jia2026guidedvla}.

\paragraph{Zero-shot evaluation.}
LIBERO-Plus \citep{fei2025liberoplus} covers seven perturbation
categories with 10,030 rollouts per policy. LIBERO-PRO
\citep{zhou2025liberopro} covers four categories with 40 conditions
and 50 rollouts per condition in each category, totaling 8,000 episodes
per policy. We pair rollouts by initial state and action noise.

\subsection{Robustness on LIBERO-Plus}
\label{sec:liberoplus-results}

\begin{table*}[t]
  \centering
  \caption{Zero-shot success (\%) on LIBERO-Plus after 20K steps of
  fine-tuning on LIBERO. Total pools 10,030 perturbation instances,
  with one rollout each. Bold marks the higher rate within each backbone, and
  $\Delta$ denotes the difference in percentage points.}
  \label{tab:cora-guidedvla-20k-main}
  \scriptsize
  \setlength{\tabcolsep}{1.5pt}
  \begin{tabular*}{\textwidth}{@{\extracolsep{\fill}}llcccccccc@{}}
    \toprule
    Backbone & Method & Camera & Robot & Language & Light
      & Background & Noise & Layout & Total \\
    \midrule
    $\pi_{0.5}$ & Stock baseline
      & 52.66 & \textbf{66.71} & \textbf{82.24} & \textbf{93.96}
      & 91.26 & 68.58 & \textbf{83.54} & 75.44 \\
    $\pi_{0.5}$ & \method
      & \textbf{59.97} & 66.39 & 81.78 & \textbf{93.96}
      & \textbf{93.03} & \textbf{72.70} & 82.69 & \textbf{77.21} \\
    & $\Delta$ (pp)
      & +7.32 & -0.32 & -0.46 & +0.00
      & +1.77 & +4.12 & -0.85 & \textbf{+1.76} \\
    \addlinespace
    $\pi_0$ & Stock baseline
      & 11.01 & 7.68 & 23.49 & 42.12
      & 28.90 & 14.12 & 33.05 & 21.71 \\
    $\pi_0$ & \textbf{\method}
      & \textbf{13.57} & \textbf{12.45} & \textbf{27.20}
      & \textbf{43.96} & \textbf{38.29} & \textbf{19.61}
      & \textbf{38.30} & \textbf{26.32} \\
    & $\Delta$ (pp)
      & +2.56 & +4.77 & +3.71 & +1.84
      & +9.39 & +5.50 & +5.25 & \textbf{+4.61} \\
    \bottomrule
  \end{tabular*}
\end{table*}

On LIBERO-Plus (Table~\ref{tab:cora-guidedvla-20k-main}), \method
raises success from 21.71\% to 26.32\% for $\pi_0$ (+462 successes)
and from 75.44\% to 77.21\% for $\pi_{0.5}$ (+177 successes).
For $\pi_0$, the largest gains occur on Background (+9.39~pp),
Noise (+5.50~pp), and Layout (+5.25~pp). For $\pi_{0.5}$, the largest
gains occur on Camera (+7.32~pp) and Noise (+4.12~pp).
On Robot, Language, and Layout, $\pi_{0.5}$ loses less than one
point per category. Appendix~\ref{app:evaluation} reports the
paired task outcomes and significance tests.

\subsection{Generalization Across Task and Semantic Shifts (LIBERO-PRO)}
\label{sec:liberopro-results}

\begin{table*}[t]
  \centering
  \caption{Zero-shot success on LIBERO-PRO after fine-tuning on LIBERO.
  Each cell gives the success rate (\%) and the number of successes
  over the total episodes. Overall pools 8,000 episodes per policy.
  Bold marks the higher rate within each backbone, and $\Delta$ is the
  difference in percentage points.}
  \label{tab:cora-libero-pro-zero-shot}
  \scriptsize
  \setlength{\tabcolsep}{2.5pt}
  \begin{tabular*}{\textwidth}{@{\extracolsep{\fill}}llccccc@{}}
    \toprule
    Backbone & Method & Semantic & Object & Position & Task & Overall \\
    \midrule
    $\pi_{0.5}$ & Stock baseline
      & 93.75 (1875/2000) & 82.60 (1652/2000)
      & \textbf{26.55 (531/2000)} & \textbf{26.95 (539/2000)}
      & \textbf{57.46 (4597/8000)} \\
    $\pi_{0.5}$ & \method
      & \textbf{95.40 (1908/2000)} & \textbf{84.55 (1691/2000)}
      & 23.05 (461/2000) & 24.80 (496/2000)
      & 56.95 (4556/8000) \\
    & $\Delta$ (pp)
      & +1.65 & +1.95 & -3.50 & -2.15 & -0.51 \\
    \addlinespace
    $\pi_0$ & Stock baseline
      & 36.15 (723/2000) & 37.05 (741/2000)
      & 2.70 (54/2000) & 9.05 (181/2000)
      & 21.24 (1699/8000) \\
    $\pi_0$ & \method
      & \textbf{44.85 (897/2000)} & \textbf{42.55 (851/2000)}
      & \textbf{3.05 (61/2000)} & \textbf{12.35 (247/2000)}
      & \textbf{25.70 (2056/8000)} \\
    & $\Delta$ (pp)
      & +8.70 & +5.50 & +0.35 & +3.30 & +4.46 \\
    \bottomrule
  \end{tabular*}
\end{table*}

\paragraph{Semantic and object transfer.}
Both backbones improve under instruction rephrasing and changes
to object geometry (Table~\ref{tab:cora-libero-pro-zero-shot}).
On Semantic and Object, respectively, $\pi_0$ gains 8.70 and
5.50~pp, and $\pi_{0.5}$ gains 1.65 and 1.95~pp. Across all four
categories, overall success increases by 4.46~pp for $\pi_0$ and
decreases by 0.51~pp for $\pi_{0.5}$.

\paragraph{Spatial and task trade-offs.}
For $\pi_{0.5}$, success falls by 3.50~pp on Position and 2.15~pp on
Task. When the workspace layout changes, the policy must locate both
the manipulated object and its destination. Our masks track only the
object (Section~\ref{sec:route-loss}). Steering attention toward it
may leave less of the visual budget for unannotated spatial references.

\subsection{Object Supervision and Budget Conservation}
\label{sec:budget-ablation}

We compare \method with direct object-attention supervision and
with a variant that omits the LSE correction in the action forward
pass. All three adapters use the same region labels and 294,912
parameters under the $\pi_0$ training protocol in Section~\ref{sec:setup}.
Table~\ref{tab:cora-budget-ablation} reports results on 1,400
prespecified LIBERO-Plus rollouts per policy.

\begin{table}[htbp]
  \centering
  \caption{Matched $\pi_0$ ablations on LIBERO-Plus after 20K training steps.
  $\Delta$ gives the success rate of \method minus each baseline in percentage
  points, with 95\% confidence intervals clustered by task.}
  \label{tab:cora-budget-ablation}
  \small
  \setlength{\tabcolsep}{3pt}
  \begin{tabular*}{\linewidth}{@{\extracolsep{\fill}}lrrrc@{}}
    \toprule
    Method & Adapter params & Success (\%) & $\Delta$ (pp) & 95\% CI (pp) \\
    \midrule
    Stock & 0 & 23.29 & $+6.50$ & $[3.00, 10.12]$ \\
    Direct Attention Supervision & 294,912 & 25.71 & $+4.07$ & $[1.14, 6.94]$ \\
    \method w/o Conservation & 294,912 & 27.43 & $+2.36$ & $[-0.79, 5.57]$ \\
    \textbf{\method (Ours)} & 294,912 & \textbf{29.79} & --- & --- \\
    \bottomrule
  \end{tabular*}
\end{table}

\paragraph{Effect of structured routing.}
\method improves success over direct supervision by 4.07~pp
(95\% CI $[1.14, 6.94]$), with gains across all seven perturbation
categories. The difference between \method and the variant without
budget conservation is $+2.36$~pp (95\% CI $[-0.79, 5.57]$).

\paragraph{Control retention.}
On 200 unperturbed LIBERO rollouts, the same $\pi_0$ checkpoints
achieve 57.5\% success for \method and 51.0\% for Stock.

\subsection{Dexterous Manipulation and Frequency-Band Adaptation}
\label{sec:dexjoco-trained}

To measure how the choice of frequency band affects learning, we train
adapters on two DexJoCo tasks. Within each task, policies share replay
data, normalization, initialization, and a 20K-step training budget.
Table~\ref{tab:cora-dexjoco-trained} reports success over 150 episodes
per checkpoint under object randomization.

\begin{table}[htbp]
  \centering
  \caption{Closed-loop success (\%) of trained DexJoCo policies under object
  randomization. Low-24 and High-24 adapt the lowest and highest 24 rotary
  pairs, respectively. Full-128 adapts all pairs. A dash marks an unevaluated
  configuration.}
  \label{tab:cora-dexjoco-trained}
  \small
  \begin{tabular*}{\linewidth}{@{\extracolsep{\fill}}lrrr@{}}
    \toprule
    Method & Adapter params & Water Plant & Bimanual Photograph \\
    \midrule
    Stock & 0 & 85.33 & 1.33 \\
    \method High-24 & 294,912 & 85.33 & --- \\
    \method Full-128 & 1,572,864 & \textbf{89.33} & 6.00 \\
    \textbf{\method Low-24 (Ours)} & 294,912 & 88.67 & \textbf{6.67} \\
    \bottomrule
  \end{tabular*}
\end{table}

\paragraph{Transfer to dexterous manipulation.}
Low-24 raises success from 85.33\% to 88.67\% on Water Plant
and from 1.33\% to 6.67\% on Bimanual Photograph.

\paragraph{Frequency selection and parameter efficiency.}
Low-24 outperforms High-24 by 3.33~pp on Water Plant at matched
capacity. Low-24 uses 81.25\% fewer adapter parameters than
Full-128, and their results differ by one success in 150 episodes
(0.67~pp) on each task.

\subsection{Analysis of Visual Attention}
\label{sec:target-attention}

\begin{table}[t]
  \centering
  \caption{Target Attention Ratio on perturbed initial observations.
  Values are the mean fraction of image attention assigned to visible
  task-object regions. Each column uses 80 observations
  from 40 task conditions and two initial states, shared across all four
  policies. Bold marks the higher ratio within each backbone.}
  \label{tab:cora-target-attention-ratio}
  \small
  \begin{tabular*}{\textwidth}{@{\extracolsep{\fill}}lccccc@{}}
    \toprule
    & \multicolumn{3}{c}{LIBERO-Plus} & \multicolumn{2}{c}{LIBERO-PRO} \\
    \cmidrule(lr){2-4}\cmidrule(l){5-6}
    Model & Camera & Background & Noise & Semantic & Object \\
    \midrule
    Stock $\pi_0$ & 0.1128 & 0.1234 & 0.1152 & 0.1127 & 0.1188 \\
    \method $\pi_0$ & \textbf{0.1286} & \textbf{0.1367}
      & \textbf{0.1352} & \textbf{0.1304} & \textbf{0.1370} \\
    \addlinespace
    Stock $\pi_{0.5}$ & 0.0423 & 0.0571 & 0.0361 & 0.0614 & 0.0705 \\
    \method $\pi_{0.5}$ & \textbf{0.0537} & \textbf{0.0736}
      & \textbf{0.0498} & \textbf{0.0767} & \textbf{0.0844} \\
    \bottomrule
  \end{tabular*}
\end{table}

\begin{figure}[t]
  \centering
  \includegraphics[width=\linewidth]{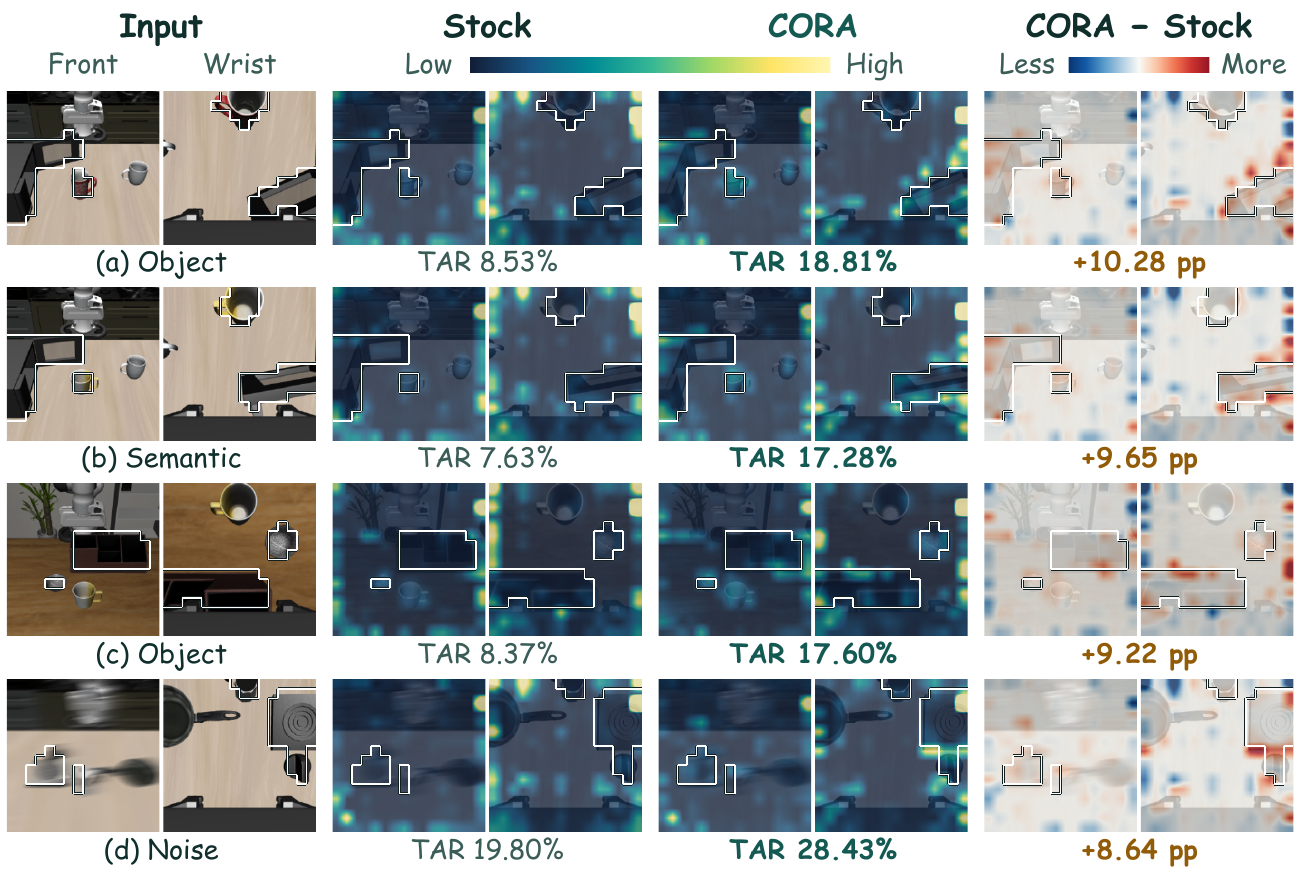}
  \caption{\textbf{Action-to-image attention in $\pi_0$.}
  The four examples show the largest TAR gains (8.64--10.28~pp)
  among 400 observations, with one example per task condition.
  White outlines mark target regions. Stock and \method share a color
  scale within each row (Appendix~\ref{app:target-attention}).}
  \label{fig:cora-attention-maps}
\end{figure}

The \emph{Target Attention Ratio} (TAR) measures the fraction of visual
attention assigned to visible task objects before the first action.
We compute TAR on 400 shared initial observations using simulator
masks (Appendix~\ref{app:target-attention}).

Across five perturbation groups (Table~\ref{tab:cora-target-attention-ratio}),
\method increases mean TAR by 1.33--2.00~pp for $\pi_0$ and 1.14--1.65~pp
for $\pi_{0.5}$. Figure~\ref{fig:cora-attention-maps} illustrates how
attention shifts across the front and wrist views.

\section{Conclusion and Limitations}
\label{sec:conclusion}

The cross-modal positional asymmetry on LIBERO suggests that action
queries can draw on spatial cues already encoded in image features.
Removing all action-to-image rotations has little effect on LIBERO
but substantially impairs control on DexJoCo. On both benchmarks,
disabling rotations for only the 24 lowest-frequency pairs changes
aggregate success by less than one percentage point.

AfterImage retains the pretrained rotations and learns a query update
within these 24 pairs. \method redistributes each action query's visual
budget toward task objects. Both backbones improve on LIBERO-Plus, with
the largest gains under camera or background shifts.

A robot that has grasped a mug still needs to find where to set it down.
Our masks track only the manipulated object. The declines on LIBERO-PRO
Position and Task for $\pi_{0.5}$ motivate testing supervision that links
objects to their destinations. Our experiments cover two related backbones
in simulation. Testing other architectures and physical robots would help
establish how widely the positional asymmetry holds.

\clearpage
\subsection*{Acknowledgments}
AfterImage takes its name from toe's song \emph{After Image}.

\subsection*{AI use statement}
The authors used generative AI to help organize, draft, and edit the manuscript.
The authors developed the methods, conducted the experiments, and take
responsibility for the technical content and results.

\subsection*{Ethics statement}
This study uses public datasets and simulation benchmarks and involves
no human participants or private data.

\subsection*{Reproducibility statement}
Appendix~\ref{app:conservation} derives the attention normalization.
Appendices~\ref{app:implementation} and~\ref{app:data} describe the model
configuration, optimization settings, and region-label processing.
Appendix~\ref{app:algorithm} gives the training algorithm, and
Appendix~\ref{app:evaluation} summarizes the evaluation protocols.
Our implementation is available at \url{https://github.com/CyanHaze/AfterImage}.

\bibliography{references}
\bibliographystyle{iclr2027_conference}

\appendix
\section{Local attention conservation}
\label{app:conservation}

For a fixed layer, head, action query, and hidden-state input,
let $Z_{\mathcal I}=\sum_{i\in\mathcal I}\exp z_i$ be the original
image partition and
$\widetilde Z_{\mathcal I}=\sum_{i\in\mathcal I}\exp(z_i+d_i)$
the partition after the query update.
Equation~\ref{eq:mass-preserving} sets
$c=\log\widetilde Z_{\mathcal I}-\log Z_{\mathcal I}$.
The corrected image partition is therefore
\begin{equation}
  \sum_{i\in\mathcal I}\exp(z_i+d_i-c)
  =\exp(-c)\widetilde Z_{\mathcal I}
  =Z_{\mathcal I}.
\end{equation}
Write $Z_{\neg\mathcal I}$ for the partition over non-image keys.
Their logits are unchanged, so the full partition remains
$Z_{\mathcal I}+Z_{\neg\mathcal I}$.
For an image key,
\begin{equation}
\begin{aligned}
  P'_i
  &=\frac{\exp(z_i+d_i-c)}
          {Z_{\mathcal I}+Z_{\neg\mathcal I}}\\
  &=\frac{Z_{\mathcal I}}
          {Z_{\mathcal I}+Z_{\neg\mathcal I}}
    \frac{\exp(z_i+d_i)}{\widetilde Z_{\mathcal I}}
   =M_{\mathcal I}\operatorname{softmax}_{\mathcal I}(z+d)_i.
\end{aligned}
\end{equation}
Thus, the update preserves the image budget and changes its
distribution over image keys. Each non-image probability is
also unchanged for this local operation. The transformer then
propagates the updated attention output to subsequent layers.

\section{Model and optimization settings}
\label{app:implementation}

Table~\ref{tab:implementation-contract} summarizes the shared
\method configuration. The selected heads use six bias-free
matrices of shape $1024\times48$, adding
$3\times2\times1024\times48=294{,}912$ parameters.
Each matrix is initialized to zero and stored in FP32.
The rotary dimensions are complete pairs from the original
head representation, using the original frequencies.

\begin{table}[ht]
  \caption{\method configuration shared by $\pi_0$ and $\pi_{0.5}$.
  Layer and head indices start at zero.
  Backbone-specific normalization and action transforms follow
  the corresponding Stock policy.}
  \label{tab:implementation-contract}
  \centering
  \small
  \begin{tabular}{@{}ll@{}}
    \toprule
    Component & Value \\
    \midrule
    Layers / heads & 15, 16, 17 / 0, 1 \\
    Rotary pairs & 104--127 (24 complete low-frequency pairs) \\
    Max relative residual & 0.25 \\
    Added parameters & 294,912 FP32 \\
    Action horizon / supervised prefix & 10 / 5 \\
    Route weight & 0.05 \\
    Global batch / FSDP devices & 16 / 2 \\
    Optimizer schedule & 10K warmup, peak/final LR $5\times10^{-5}$ \\
    EMA & disabled \\
    \bottomrule
  \end{tabular}
\end{table}

The $\pi_{0.5}$ suffix begins with action queries.
In $\pi_0$, a continuous state token precedes the action queries,
so the adapter uses an action-query offset of one.
This offset aligns the same five supervised action queries
across the two backbones.

\section{Region targets and image processing}
\label{app:data}

We use the stage-aware object-region annotations provided with the
LIBERO demonstrations \citep{jia2026guidedvla}. The front and wrist
views each provide a $16\times16$ array with values in $[0,1]$.
These targets are aligned with the vision-token grid and indicate
the coverage of the task-relevant region at each patch.
The third, padded camera slot has a zero target.

Spatial augmentation is disabled for both Stock and \method
to preserve the alignment between the annotated patch targets
and image tokens. Color augmentation affects RGB images only.

\section{Training algorithm}
\label{app:algorithm}

Algorithm~\ref{alg:cora} describes one training step for a transformer
with $L$ layers.
The forward and auxiliary paths share the adapter matrices
$W=\{W_{lh}\}$. In the algorithm, $W_l$ denotes the matrices
at layer $l$, and $\operatorname{sg}$ denotes stop-gradient.
The auxiliary path has the same attention probabilities as the
forward path but detaches its base inputs. Its gradients
therefore reach the current adapter directly.

\begin{paperalgorithm}[t]
  \paperalgorithmcaption{One CORA training step}
  \label{alg:cora}
  \small
  \noindent\textbf{Input:} minibatch $(o,a,m)$, non-adapter parameters
  $\theta$, adapter matrices $W$, selected layers $\mathcal{S}$, heads
  $\mathcal{H}$, rotary pairs $\mathcal{B}$, image keys $\mathcal{I}$, route
  weight $\lambda_{\mathrm{route}}$.\par
  \noindent\textbf{Output:} updated $(\theta,W)$.\par
  \begin{paperalgorithmic}
    \algline{1}{Sample flow time $\tau$ and noise $\epsilon$, construct the
      noisy action $a_\tau$ and encode $o$.}
    \algline{2}{Set $\mathcal{L}_{\mathrm{route}}\gets0$.}
    \algline{3}{\textbf{for} transformer layer $l=0,\ldots,L-1$ \textbf{do}}
    \algline{4}{\algindent Compute the base $Q_l,K_l,V_l$ and logits $Z_l$, then
      set $\widetilde Z_l\gets Z_l$.}
    \algline{5}{\algindent \textbf{if} $l\in\mathcal{S}$ \textbf{then}}
    \algline{6}{\algindent\algindent Compute $\Delta\mathbf q_{lhq,\mathcal{B}}$
      for $h\in\mathcal{H}$ and each action query $q$ using
      Equation~\ref{eq:bounded-query}.}
    \algline{7}{\algindent\algindent Rotate $\Delta\mathbf q$ with the corresponding
      base RoPE frequencies and compute $d_{lhqi}$ for $i\in\mathcal{I}$.}
    \algline{8}{\algindent\algindent Replace only the selected
      action-to-image entries of $\widetilde Z_l$ using the conserving
      correction in Equation~\ref{eq:mass-preserving}.}
    \algline{9}{\algindent\algindent Recompute $\bar d_l$ from
      $\operatorname{sg}(x_l,Q_l,K_l)$ and $W_l$, then apply
      Equation~\ref{eq:mass-preserving} to $\operatorname{sg}(Z_l)$ and
      $\bar d_l$.}
    \algline{10}{\algindent\algindent Compute $\ell_l$ by averaging
      $-\log r_{lq}$ from Equation~\ref{eq:conditional-region-mass} over the
      first five action queries with visible targets.}
    \algline{11}{\algindent\algindent
      $\mathcal{L}_{\mathrm{route}}\gets
      \mathcal{L}_{\mathrm{route}}+\ell_l/|\mathcal{S}|$.}
    \algline{12}{\algindent \textbf{end if}}
    \algline{13}{\algindent Advance the transformer block using
      $\operatorname{softmax}(\widetilde Z_l)V_l$.}
    \algline{14}{\textbf{end for}}
    \algline{15}{Compute $\mathcal{L}_{\mathrm{flow}}$ from the predicted
      action flow and set
      $\mathcal{L}=\mathcal{L}_{\mathrm{flow}}+
      \lambda_{\mathrm{route}}\mathcal{L}_{\mathrm{route}}$.}
    \algline{16}{Set $g_\theta\gets\nabla_\theta
      \mathcal{L}_{\mathrm{flow}}$ and $g_W\gets\nabla_W\mathcal{L}$, then update
      $(\theta,W)$.}
  \end{paperalgorithmic}
\end{paperalgorithm}

During inference, each denoising step executes the forward
intervention in Lines~3--8 and 12--14. Region labels and
Lines~9--11 are omitted. Zero initialization gives $d=0$ and
$c=0$, so the initial adapted policy equals the base policy.

\section{Evaluation details}
\label{app:evaluation}

\paragraph{Frozen-policy diagnostics.}
The LIBERO positional experiment evaluates each condition
over three evaluation seeds, 10 tasks per suite, and 50 trials
per task and seed. Each suite contains 1,500 episodes and the
four-suite aggregate contains 6,000
(Table~\ref{tab:libero-rope-identity-full}).
On DexJoCo, each condition in
Table~\ref{tab:dexjoco-action-image-positional-ablation} covers 11 tasks
with 50 episodes per task and evaluation seed, for 1,650 episodes
across three seeds under each of RandObj and RandFull.

\providecommand{\liberoresult}[2]{\shortstack{#1\%\\(#2)}}
\begin{table*}[t]
  \centering
  \caption{Full LIBERO positional-sensitivity results corresponding to
  Table~\ref{tab:libero-rope-identity}. Q/K identity removes the indicated
  RoPE rotations while keeping model weights fixed. Each entry reports the
  success rate with successes/episodes in parentheses. Each suite pools 10
  tasks, three evaluation seeds, and 50 trials per task and seed. All Suites
  pools 6,000 episodes.}
  \label{tab:libero-rope-identity-full}
  \small
  \setlength{\tabcolsep}{3.8pt}
  \begin{tabular}{@{}lccccc@{}}
    \toprule
    Condition & LIBERO-10 & Goal & Object & Spatial & All Suites \\
    \midrule
    \textbf{Stock RoPE (baseline)}
      & \liberoresult{92.47}{1387/1500}
      & \liberoresult{97.67}{1465/1500}
      & \liberoresult{98.73}{1481/1500}
      & \liberoresult{98.80}{1482/1500}
      & \liberoresult{96.92}{5815/6000} \\
    All Q/K identity
      & \liberoresult{21.27}{319/1500}
      & \liberoresult{51.07}{766/1500}
      & \liberoresult{49.93}{749/1500}
      & \liberoresult{32.93}{494/1500}
      & \liberoresult{38.80}{2328/6000} \\
    Image Q/K identity
      & \liberoresult{28.07}{421/1500}
      & \liberoresult{70.40}{1056/1500}
      & \liberoresult{65.27}{979/1500}
      & \liberoresult{40.13}{602/1500}
      & \liberoresult{50.97}{3058/6000} \\
    Action Q/K identity
      & \liberoresult{88.27}{1324/1500}
      & \liberoresult{96.07}{1441/1500}
      & \liberoresult{96.00}{1440/1500}
      & \liberoresult{92.80}{1392/1500}
      & \liberoresult{93.28}{5597/6000} \\
    A$\rightarrow$I Low-24 Q/K identity
      & \liberoresult{91.20}{1368/1500}
      & \liberoresult{97.47}{1462/1500}
      & \liberoresult{98.93}{1484/1500}
      & \liberoresult{98.67}{1480/1500}
      & \liberoresult{96.57}{5794/6000} \\
    A$\rightarrow$I High-24 Q/K identity
      & \liberoresult{93.87}{1408/1500}
      & \liberoresult{97.73}{1466/1500}
      & \liberoresult{98.47}{1477/1500}
      & \liberoresult{98.07}{1471/1500}
      & \liberoresult{97.03}{5822/6000} \\
    A$\rightarrow$I Full Q/K identity
      & \liberoresult{92.53}{1388/1500}
      & \liberoresult{97.47}{1462/1500}
      & \liberoresult{98.47}{1477/1500}
      & \liberoresult{97.93}{1469/1500}
      & \liberoresult{96.60}{5796/6000} \\
    \bottomrule
  \end{tabular}
\end{table*}

For LIBERO-Plus and LIBERO-PRO, we use evaluation seed~0 and match
the initial state and action noise across policies for each task.

\paragraph{LIBERO-Plus.}
The seven groups contain 1,599 Camera, 1,550 Robot,
1,537 Language, 1,142 Light, 1,076 Background, 1,601 Noise,
and 1,525 Layout instances, for a total of 10,030.
We use the official classification and compute the overall
score from total successes over one rollout per instance.

The $\pi_0$ comparison contains 2,178 Stock and 2,640
\method successes. Its paired outcomes include 737 Stock-only
and 1,199 \method-only successes
(two-sided exact McNemar $p=6.46\times10^{-26}$).
For $\pi_{0.5}$, the corresponding totals are 7,567 and 7,744,
with 712 Stock-only and 889 \method-only successes
($p=1.07\times10^{-5}$).
For $\pi_0$, six category differences remain significant under
a seven-way Bonferroni correction. Light has $p=0.280$ before
correction. For $\pi_{0.5}$, Camera and Noise remain significant
under the same correction.

\paragraph{LIBERO-PRO.}
Each of the four evaluated perturbation categories contains
10 conditions from each of LIBERO-Spatial, LIBERO-Object,
LIBERO-Goal, and LIBERO-10. The 50 rollouts per condition use
initial-state indices 0--49.
This yields 2,000 episodes per category, 8,000 per policy,
and 32,000 across the four policies.

\paragraph{Target Attention Ratio.}
\label{app:target-attention}
For each of Camera, Background, and Noise, we sample 10 LIBERO-Plus
conditions per suite without replacement. For Semantic and Object,
we use all 40 LIBERO-PRO conditions per category. The first two
initial states of each condition yield 400 observations with visible
targets (Table~\ref{tab:cora-target-attention-ratio}). After ten
settling steps, all four policies receive the same images, states,
instructions, and initial Gaussian action noise.

For measurement, we take the union of the visible simulator instances
listed as objects of interest in each task definition. We map
fixture regions to their segmented parent objects.
RGB images and masks share the front- and wrist-view orientation.
Masks are resized to $224\times224$ with nearest-neighbor interpolation,
then averaged over $14\times14$ pixel patches to obtain fractional
occupancy on the $16\times16$ token grid. Both views contribute to
the ratio, and the padded camera slot is excluded.

We pool shared-softmax probability mass across heads 0 and 1 before
computing Equation~\ref{eq:conditional-region-mass}, using each policy's
own attention probabilities. We then average the ratios over layers
15--17, action queries 0--4, all ten denoising steps, and the 80
observations in each category.

\paragraph{Attention visualization.}
The maps in Figure~\ref{fig:cora-attention-maps} sum to one across both
views. TAR is the inner product of the original patch map and the fractional
target mask. For display, we interpolate each camera grid separately
and use a shared color scale for Stock and \method within each row.
The scale extends to the joint 99th percentile. Difference maps use a
symmetric scale set by the 99th percentile of absolute differences.

\end{document}